\documentclass[a4paper, 10pt, conference]{ieeeconf}
\usepackage{xcolor}
\usepackage{graphicx}
\usepackage{dcolumn}
\usepackage{bm}
\usepackage{cite}
\usepackage[utf8]{inputenc}
\usepackage[T1]{fontenc}
\usepackage{mathptmx}
\usepackage{amsmath}
\usepackage{etoolbox}
\usepackage{gensymb}
\usepackage{array}
\usepackage{tabularx}
\IEEEoverridecommandlockouts
\title{\LARGE \bf
Toward Snake-Like Magnetic Microrobots: Fabrication and Assembly of Rigid-Jointed and Compliant Modular Chains
}

\author{
Yang Yang$^{1}$, Oliver J. Shindell$^{1}$, and David J. Cappelleri$^{1,2,3}$%
\thanks{$^{1}$Multi-Scale Robotics and Automation Lab, School of Mechanical Engineering, Purdue University, West Lafayette, IN 47907, USA. $\{$yang2499, oshindel, dcappell$\}$@purdue.edu}%
\thanks{$^{2}$Weldon School of Biomedical Engineering, Purdue University, West Lafayette, IN 47907, USA}%
\thanks{$^{3}$Purdue Institute for Cancer Research, Purdue University, West Lafayette, IN 47907, USA}%
}

\begin{document}
\maketitle
\thispagestyle{empty}
\pagestyle{empty}

\begin{abstract}
Snake-like magnetic microrobots composed of interconnected magnetic modules offer potential for shape reconfiguration and navigation in confined environments, but their physical realization remains challenging because of microscale fabrication and assembly constraints. This work presents two architectures incorporating cubic permanent micromagnets with alternating orientations into chains fabricated by two-photon polymerization. In the rigid-jointed architecture, geometric clearances, substrate-connected supports, and joint-aware writing-block segmentation preserve inter-module mobility, while removable alignment structures and staged polarity management facilitate manual assembly at the 250~$\mu$m magnet scale. A three-module specimen exhibits relative module motion in two experimental planes under a 18~mT, 1~Hz uniform rotating magnetic field. The second proposed architecture is a compliant four-module IP-PDMS chain with rhombus-shaped elastomeric linkages and 100~$\mu$m magnets, fabricated and assembled using micromanipulator-assisted insertion with tailored end-effectors. The manufacturing considerations from both architectures are distilled into a mobility-management framework that preserves intended mobility during fabrication, temporarily constrains it during assembly, and releases the constraints after magnet integration. The resulting guidelines provide a manufacturing basis for the development of articulated magnetic microstructures.
\end{abstract}

\section{INTRODUCTION}

Magnetically actuated microrobots enable wireless actuation without onboard power \cite{nelson2022magnetically, huo2025design, yang2026magnetically} and are being developed for minimally invasive intervention \cite{hwang2022electromagnetically, landers2025clinically}, targeted therapy \cite{li2022diatom, zhang2026magnetically}, microscale manipulation \cite{liu2023responsive, cheng2025magnetic}, and navigation in confined biological environments \cite{liu2024autonomous, akolpoglu2025navigating}. Existing magnetic microrobots commonly employ monolithic rigid bodies or compliant structures \cite{liu2023review, xu2024survey}. Rigid microrobots typically generate propulsion through whole-body motion, such as tumbling or helical swimming \cite{yang2024design, davis2025tumbling, duygu2025surface}, whereas soft microrobots exploit distributed compliance and stimuli-responsive materials for adaptive deformation \cite{tan2024shape, yang2025two, song2025magnetic}. Although articulated microscale systems with discrete joints have also been demonstrated, many reported implementations remain at relatively larger dimensions, lack modular magnetic integration, or require complex fabrication and assembly procedures \cite{murthy2012afam, zhang2019design, ramirez2025springtail}.

A snake-like microrobot, whose body consists of many segments that can move relative to one another, could conform to and travel through confined paths that are difficult for a single rigid body. One way to approach such a robot is to discretize the body into interconnected modules, each containing a permanent micromagnet with a prescribed dipole orientation. Assigning different magnetic orientations to neighboring modules generates different applied magnetic torques under a uniform field, promoting relative motion \cite{davis2024mobile, davis2026force}. However, realizing such architectures introduces manufacturing challenges beyond those encountered in monolithic structures. Although two-photon polymerization (2PP) enables high-resolution fabrication of articulated microstructures, insufficient clearances, unsupported overhangs, and printing-induced discontinuities can compromise joint functionality \cite{jian2024two, zhang2025biohybrid, askey2025exploiting}. Furthermore, embedding permanent micromagnets into a mechanically unconstrained chain is complicated by magnetic interactions, dimensional variations of individual magnets, and the absence of stable handling interfaces \cite{yang2025magprint, zhao2025automated, OliverS2025}.

This work presents two architectures for snake-like magnetic microrobots, both adopting an alternating magnet orientation scheme as a common design premise. The rigid-jointed architecture follows the mechanical configuration of macroscale snake robots, employing permanent micromagnets with a side length of 250~$\mu$m in modules interconnected by revolute micro-joints. Fabrication-aware clearance design, integrated supports, and joint-aware writing-block segmentation are introduced to preserve joint mobility, while removable alignment structures and staged polarity management facilitate manual assembly. Experimental relative module motion in two planes has been demonstrated. A second compliant architecture employs an IP-PDMS chassis with rhombus-shaped elastomeric linkages and 100~$\mu$m magnets, assembled using a micromanipulation platform with tailored end-effectors. The manufacturing considerations from both architectures are generalized into a mobility-management framework and corresponding fabrication and assembly guidelines (Table~\ref{tab:guidelines}). The principal contribution is the physical realization of articulated magnetic microstructures and the identification of manufacturing principles that support the subsequent development of snake-like microrobots.

\begin{figure*}[!t]
\centering
\includegraphics[width=1.0\textwidth]{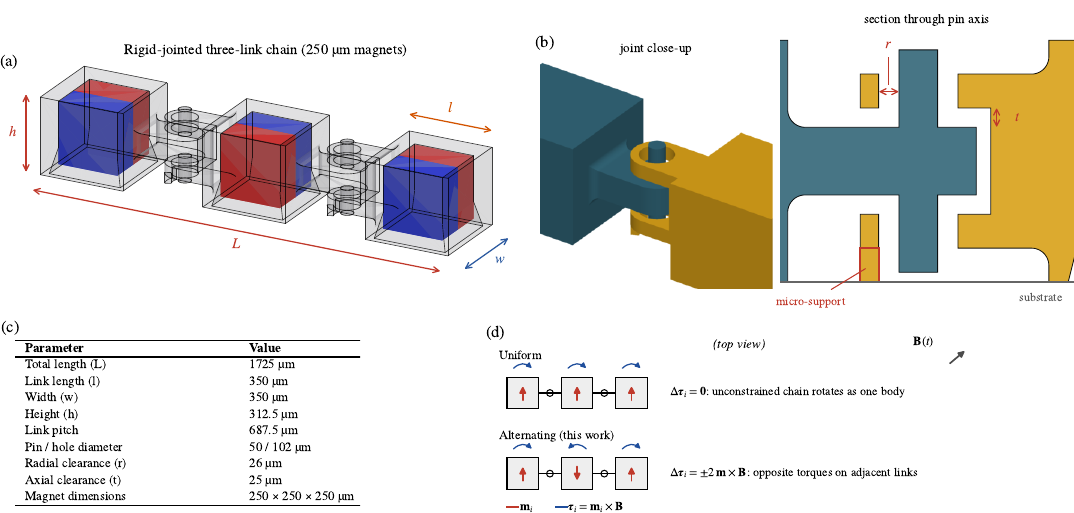}
\caption{Design principles and geometric parameters of the rigid-jointed three-module chain with embedded 250~$\mu$m cubic permanent micromagnets. (a) CAD model of the chain with alternating magnet orientations (red/blue: N/S) and pin–hinge revolute micro-joints. (b) Enlarged joint geometry and cross-sectional view through the pin axis, illustrating the radial clearance (r), axial clearance (t), and substrate-connected micro-support feature beneath the overhanging hinge arm. (c) Geometric parameters of the rigid-jointed chain. (d) Top-view comparison of the applied magnetic torque distributions for uniform and alternating magnet orientations under the same instantaneous magnetic field in the initial straight configuration.}
\label{fig:Design}
\end{figure*}

\section{Magnet Orientation and Differential Magnetic Torque}
\label{sec:magnet_orientation}

The architecture employs an alternating magnet orientation pattern: odd-numbered modules share one dipole orientation, and even-numbered modules are oriented in the opposite direction (Fig.~\ref{fig:Design}). In a spatially uniform external magnetic field $\mathbf{B}(t)$, the magnetic force arising from the external field gradient is negligible. The external field applies a magnetic torque to each embedded permanent micromagnet given by
\begin{equation}
\boldsymbol{\tau}_i = \mathbf{m}_i \times \mathbf{B}(t),
\label{eq:magnetic_torque}
\end{equation}
where $\mathbf{m}_i$ is the magnetic dipole moment of module $i$. Assuming identical dipole magnitudes and an initially straight chain, the alternating orientation pattern is expressed as $\mathbf{m}_i=(-1)^{i+1}\mathbf{m}$. The difference between the applied torques on adjacent modules is then
\begin{equation}
\begin{aligned}
\Delta\boldsymbol{\tau}_i
&=\boldsymbol{\tau}_i-\boldsymbol{\tau}_{i+1}\\
&=2(-1)^{i+1}\mathbf{m}\times\mathbf{B}(t).
\end{aligned}
\label{eq:dtau}
\end{equation}
For comparison, a uniformly oriented chain ($\mathbf{m}_i=\mathbf{m}$) gives $\Delta\boldsymbol{\tau}_i=\mathbf{0}$ in the initial straight configuration. Under ideal unconstrained conditions, identical applied torques favor collective rotation; this does not preclude relative motion under mechanical constraints. Alternating orientation produces opposing rotational tendencies on adjacent modules whenever $\mathbf{m}\times\mathbf{B}(t)\neq\mathbf{0}$. For identical magnets and a given field magnitude, the maximum magnitude of the initial adjacent-module torque difference is $2\lVert\mathbf{m}\rVert\lVert\mathbf{B}\rVert$, attained when the opposing dipoles are perpendicular to the field. Alternative orientation patterns, such as progressively rotated dipoles, can produce different distributions of applied torque. The alternating scheme is selected here because it requires only two insertion orientations, simplifying polarity management (Sections~\ref{sec:manual} and~\ref{sec:auto}).

Equation~\eqref{eq:dtau} describes the initial difference in applied torques, not the internal reaction moment or generalized driving torque of an individual joint. The torque component capable of driving a revolute joint depends on its axis and the mechanical constraints of the entire chain. As the modules rotate, their dipole orientations change relative to the field, and the response is further influenced by inter-module magnetic interactions, friction, gravity, and inertia. The simplified comparison motivates the selected magnetic arrangement; it does not predict joint trajectories or establish superior controllability.

\section{Rigid-Jointed Modular Chain}
\label{sec:rigid}

\subsection{Design}
\label{sec:rigid_design}

Inspired by revolute joints in conventional robotic manipulators and macroscale snake robots, the rigid-jointed chain comprises block-shaped housings connected by miniature pin--hinge joints. Each module houses a 250~$\mu$m cubic permanent micromagnet (SuperMagnetMan) shown in Fig.~\ref{fig:Design}(a). The nominal single-axis revolute joint provides one rotational degree of freedom (DOF) between adjacent modules, localizing relative motion at the joint rather than relying on deformation of the chassis material. The architecture retains two joints and both prescribed magnetic orientations, with M1 and M3 sharing one direction and M2 reversed. 

Two geometric clearances are introduced to address manufacturing and mechanical constraints (Fig.~\ref{fig:Design}(b)). The radial clearance $r=26$~$\mu$m, defined as the difference between the hinge inner radius (51~$\mu$m) and the pin radius (25~$\mu$m), provides space for relative rotation and developer access. Insufficient separation can lead to unintended polymerized connections or residual resin retention within the joint interface, immobilizing the pin and hinge. The axial clearance $t=25$~$\mu$m between the hinge arm and adjacent structural surface reduces the risk of axial interference and provides an additional path for resin removal.

An integrated micro-support beneath the overhanging hinge arm, highlighted in the section view of Fig.~\ref{fig:Design}(b), provides a substrate-connected support path during printing. Without adequate support, the hinge arm may deform and contact neighboring features. The support is designed to stabilize the overhang without obstructing the intended joint motion after fabrication.

\begin{figure*}[!t]
\centering
\includegraphics[width=1.0\textwidth]{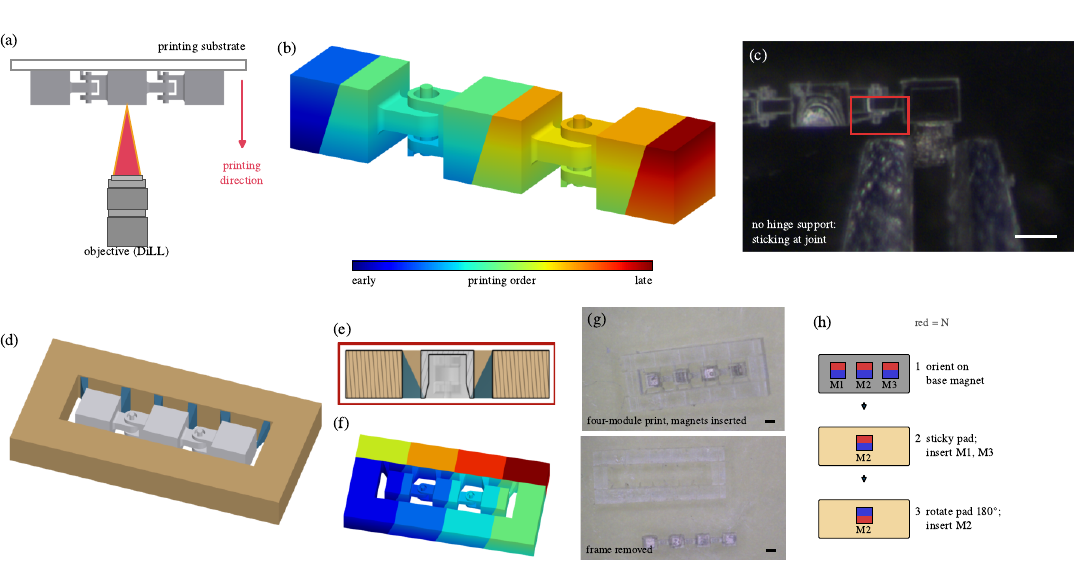}
\caption{Fabrication and manual assembly of the rigid-jointed chain (250~$\mu$m magnets).  (a) Dip-in laser lithography (DiLL) configuration and printing direction. (b) Joint-aware writing-block segmentation; colors indicate printing order from early (blue) to late (red). (c) Unintended sticking at a joint printed without the hinge micro-support (red box). (d) Three-module chain within a rectangular outer frame (tan), with temporary alignment connectors (blue). (e) Sectional side view of the temporary connectors. (f) Writing-block segmentation of the framed design, including boundaries at the auxiliary connectors to facilitate release. (g) Four-module demonstration of the same manual assembly strategy before (top) and after (bottom) frame removal. (h) Staged polarity management: magnets are aligned using a reference magnet and transferred to an adhesive pad; after insertion of M1 and M3, the pad is rotated by 180\degree\ for insertion of M2. Scale bars: 250~$\mu$m.}
\label{fig:Rigid}
\end{figure*}

\subsection{Fabrication}
\label{sec:rigid_fab}

All structures in this work are fabricated using a Photonic Professional GT2 two-photon 3D printer (Nanoscribe) in dip-in laser lithography (DiLL) mode, in which the objective is immersed directly in the photoresist (Fig.~\ref{fig:Rigid}(a)). The rigid-jointed chain is printed using IP-Q with a 10$\times$ objective, which accommodates the 250~$\mu$m magnet-scale geometry within a practical printing time.

Writing-block segmentation is distinguished here from conventional layer slicing. To preserve mechanically critical regions, block boundaries are placed within the magnet housings rather than across revolute joints (Fig.~\ref{fig:Rigid}(b)). Stitching discontinuities at a hinge may introduce stress concentrations or geometric steps that interfere with relative motion. Each writing block is designed to maintain at least one structural feature connected to the substrate during printing; at the joint, the integrated micro-support provides this attachment. Without this feature, an unsupported hinge arm may contact the neighboring structure, as illustrated by the unintended sticking in Fig.~\ref{fig:Rigid}(c). Removal of residual resin from the joint interfaces before final curing is a further consideration for rigid-joint fabrication. A post-assembly isopropyl alcohol rinse followed by thermal and UV post-curing is the rigid-chain processing approach described here.

\subsection{Manual Assembly with Temporary Alignment Structures}
\label{sec:manual}

Before magnet insertion, the chain behaves as a mechanically unconstrained multi-body chain. Gripping a small region with conventional tweezers may induce unintended joint rotation, and each inserted magnet introduces magnetic interactions that can disturb the alignment of the remaining cavities. At the 250~$\mu$m magnet scale, the modules are large enough for tweezer-based handling, provided that this mobility is temporarily suppressed. A temporary alignment frame is therefore incorporated into the printed structure (Fig.~\ref{fig:Rigid}(d), (e)).

The rectangular outer frame provides a rigid interface for gripping with conventional tweezers. Thin auxiliary connectors link the module bodies to the frame, restricting unwanted relative rotation and maintaining cavity alignment during sequential insertion. These connectors are designed with small cross-sectional areas to facilitate detachment after assembly. Selected printing block boundaries are deliberately located at the auxiliary connectors, rather than at functional hinges, to provide preferential separation locations (Fig.~\ref{fig:Rigid}(f)). Following magnet integration, the temporary connectors and frame are mechanically removed to restore the intended articulation. The architecture uses a repeatable module and joint geometry that can be extended to different module counts. Fig.~\ref{fig:Rigid}(g) shows this workflow on a four-module print of the same link and frame design, while the available three-module configuration is used to evaluate joint functionality. The additional printed material and fabrication time constitute a trade-off for improved handling accessibility.

Polarity management is also adapted for manual handling. Direct insertion from a reference magnet can be difficult because the partially assembled chain may be attracted to the reference magnet, causing unintended movement and loss of the established orientation reference. To address this issue, all micromagnets are first aligned using a reference magnet and transferred to a non-magnetic adhesive handling surface (PYBLab Sticky Pad, SP00010). Magnets 1 and 3 are inserted first; the pad is subsequently rotated by 180\degree, and magnet 2 is inserted with the opposite polarity (Fig.~\ref{fig:Rigid}(h)). Separating polarity identification from insertion limits direct interaction between the partially assembled structure and the large reference magnet.

\begin{figure}[!t]
\centering
\includegraphics[width=1.0\columnwidth]{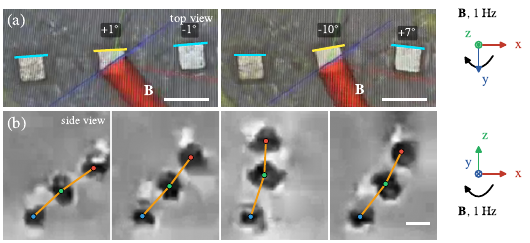}
\caption{Relative module motion of the assembled three-module rigid chain under an 18~mT, 1~Hz rotating magnetic field with one terminal module constrained. (a) Top view under XY-plane field rotation. The red arrow is the instantaneous external field direction displayed by the control software. Colored lines mark visible module edges, and numerical annotations indicate angular measurements. (b) Side view under XZ-plane field rotation (contrast enhanced); dots identify tracked magnet centroids, with the constrained module shown in blue. The axes at right identify the experimental field-rotation planes; for a right-handed interpretation of (a), positive $z$ is directed into the image plane. Scale bars: (a) approximately 500~$\mu$m, (b) 250~$\mu$m. }
\label{fig:Actuation}
\end{figure}

\subsection{Experimental Feasibility of Relative Module Motion}
\label{sec:validation}

The objective of this test is to verify rotational functionality following fabrication and magnet integration. The chain is positioned at the center of an eight-coil magnetic field generator (MFG-100i, MagnebotiX), with one terminal module fixed to a PDMS-coated sample holder to constrain global rigid-body motion. A uniform field of 18~mT, the maximum available field magnitude in the reported setup, is rotated at 1~Hz. Two experimental configurations are investigated: XY-plane and XZ-plane field rotation, with motion recorded from the top and side, respectively.

The applied magnetic torque distribution is interpreted using~\eqref{eq:magnetic_torque} and~\eqref{eq:dtau}. The experiment addresses is intended to only establish joint functionality. Noting that friction, gravitational loading, inertia, and inter-module magnetic interactions also play a role. A nominal revolute joint permits rotation about its pin axis only. The reported XY and XZ motions are defined in the experimental coordinate system.

Both experimental configurations exhibit relative module motion (Fig.~\ref{fig:Actuation}). In the XY configuration, angular displacement is estimated from the visible top edges of the modules. The middle module exhibits a rotation of up to approximately 15\degree\ relative to the fixed module, and the middle and free modules exhibit opposing rotational tendencies (Fig.~\ref{fig:Actuation}(a)). In the XZ configuration, magnet centroids are extracted from the side-view recording. The two centroid-derived angular signals exhibit a dominant frequency of 1.07~Hz, close to the applied field frequency of 1~Hz. Over eight actuation cycles within a single recording, the reported peak-to-peak angular excursions for the proximal and distal centroid-derived signals are $29.8\pm2.0\degree$ and $37.9\pm2.4\degree$, respectively (Fig.~\ref{fig:Actuation}(b)). The visible relative motion in both configurations demonstrates that the tested articulated joints remain movable following fabrication and assembly. Cyclic motion is observed without visible immobilization in the analyzed recordings. These results support the combined clearance, support, and cleaning strategy for the tested specimen. These results motivate future investigations of planar microrobot navigation and propulsion.

\subsection{Free-Chain Behavior and Motivation for Distributed Compliance}
\label{sec:free}

In an exploratory free-chain observation, removal of the terminal constraint allows the rigid chain to continue exhibiting relative module motion under magnetic actuation; however, no observable net translation is obtained under the tested conditions. We attribute this to how motion is generated in the rigid-jointed design. Relative motion is concentrated at two hinges, and within each field cycle the links swing back and forth about them; the chain lacks a mechanism to convert this hinge-localized rotation into sufficient net propulsive force against substrate friction or fluid drag. Part of each stroke is also absorbed by the joint clearances that are required for mobility. A body that bends continuously along its length, so that different segments interact with the surroundings at different phases as in undulatory locomotion, is expected to be a more effective route to net propulsion. This motivates the compliant design in Section~\ref{sec:compliant}.

\section{Compliant IP-PDMS Chain}
\label{sec:compliant}

\subsection{Design}
The compliant chain uses four modules instead of three. With an alternating orientation, the net dipole moment of the chain is $\sum_i \mathbf{m}_i=\mathbf{m}$ for three modules but $\sum_i \mathbf{m}_i=\mathbf{0}$ for four, so the net applied torque on a straight four-module chain in a uniform field vanishes, $\sum_i \boldsymbol{\tau}_i=\big(\sum_i\mathbf{m}_i\big)\times\mathbf{B}=\mathbf{0}$. The field then acts mainly through the opposite torques on adjacent modules, i.e., through relative bending, rather than also rotating the body as a whole, which is consistent with the free-chain behavior observed in Section~\ref{sec:free}. In addition, three deformable links allow bending at more than two locations along the body, which better approximates the distributed, wave-like body deformation that the rigid chain could not provide.

\begin{figure*}[!t]
\centering
\includegraphics[width=1.0\textwidth]{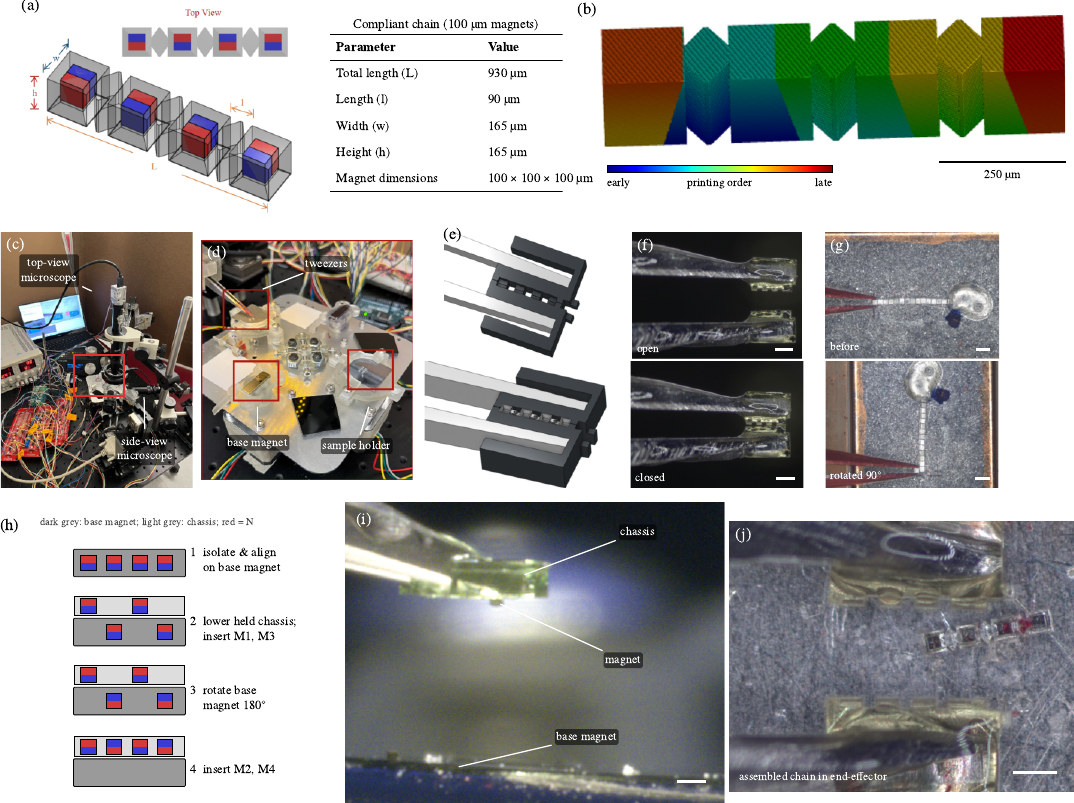}
\caption{Design, fabrication, and micromanipulator-assisted assembly of the compliant IP-PDMS chain (100~$\mu$m magnets). (a) Design with rhombus-shaped IP-PDMS linkages; inset: top view of the alternating magnet orientations. The table lists the geometric parameters. (b) Joint-aware printing block segmentation; colors indicate printing order. (c) Custom platform with top- and side-view microscopes; the red box identifies the working stage. (d) Working stage with tweezers, base magnet, and sample holder. (e) CAD model of the tailored end-effector with the chassis before and after magnet integration. (f) Fabricated end-effector in open and closed configurations. (g) Isolation of a terminal micromagnet from a stored chain by holding the magnet with tweezers and rotating the base magnet by 90\degree. (h) Sequential insertion of M1 and M3, followed by a 180\degree\ base-magnet rotation and insertion of M2 and M4 with opposite polarity. (i) Side view during magnet insertion. (j) Assembled chain released by the tailored end-effector. Scale bars: 250~$\mu$m.}
\label{fig:Compliant}
\end{figure*}

The compliant chassis is fabricated from IP-PDMS (Nanoscribe), a two-photon polymerizable elastomeric photoresist based on polydimethylsiloxane (PDMS) (Fig.~\ref{fig:Compliant}(a)). Relative motion between adjacent modules is accommodated through elastic deformation rather than discrete mechanical joints, providing an alternative to clearance-based articulation.

A rhombus-shaped linkage is adopted instead of a uniform rectangular connector (Fig.~\ref{fig:Compliant}(a)). The variable cross-sectional geometry is intended to tailor the spatial distribution of bending stiffness, $EI(s)$, where $E$ is the elastic modulus and $I(s)$ is the local second moment of area along the linkage. Narrower regions are intended to facilitate localized elastic deformation under magnetic loading, while larger cross-sectional regions maintain structural continuity between neighboring magnet housings. This geometric differentiation is intended to promote relative angular motion without mechanical joints. The stiffness distribution and the proposed deformation mechanism have not been quantitatively verified; magnetic actuation of this architecture remains to be investigated (Section~\ref{sec:limitations}).

Under the investigated printing conditions, fabrication at the 250~$\mu$m magnet scale requires extended printing times and multiple stitched writing blocks. Deformation and substrate detachment encountered during fabrication of larger IP-PDMS structures motivate a reduction in overall dimensions. The compliant chain investigated in this work is therefore designed to accommodate 100~$\mu$m cubic permanent micromagnets and has a total length of 930~$\mu$m (Fig.~\ref{fig:Compliant}(a)). This scale reflects the practical constraints of the employed printing process, rather than an intrinsic size limit of IP-PDMS.

\subsection{Fabrication}

The IP-PDMS structure is printed using a 25$\times$ objective. As in the rigid chain, writing-block boundaries are placed within the magnet housings rather than across the flexible linkages (Fig.~\ref{fig:Compliant}(b)). Owing to the low viscosity and weaker substrate adhesion of IP-PDMS, the ITO-coated glass substrate is plasma-treated before resin application. A droplet of resin is applied to both the substrate and the mounted objective, and the substrate holder is loaded promptly to facilitate droplet bridging during sample approach. Successful droplet contact is visually confirmed before interface detection. The remaining printing parameters follow the standard IP-PDMS recipe.

\subsection{Micromanipulator-Assisted Assembly with Tailored End-Effectors}
\label{sec:auto}

Manual insertion with conventional tweezers is difficult for the compliant configuration under the investigated conditions. The IP-PDMS chassis deforms locally under gripping forces and offers limited surface friction; the housings designed for 100~$\mu$m magnets are difficult to position consistently, and dimensional variations among commercial cubic micromagnets (SuperMagnetMan) result in varying insertion-force requirements. The micromanipulation platform and end-effector design approach reported in \cite{OliverS2025} are therefore adapted to insert the magnets individually while the chassis is constrained (Fig.~\ref{fig:Compliant}(c), (d)).

The tailored end-effector distributes gripping forces over the chassis surfaces to reduce localized loading on the fragile IP-PDMS structure. It also provides a contact surface for applying normal insertion loads despite the limited friction of the compliant chassis and variations in magnet size. A geometrically conforming cavity constrains relative module motion and maintains alignment between magnet cavities and individual micromagnets during insertion (Fig.~\ref{fig:Compliant}(e), (f)). 

The tweezer-based interface can additionally be used for micromagnet handling. Individual micromagnets are isolated from a chain stored on a larger base magnet. One micromagnet is anchored to the base magnet, and additional magnets are attached to form the chain. To remove a terminal magnet, the tweezers constrain its orientation while the base magnet and remaining chain are rotated by 90\degree (Fig.~\ref{fig:Compliant}(g)). This changes the relative dipole orientations and reduces the attractive interaction sufficiently to facilitate separation in the employed configuration. The chain is then returned to its original orientation, and the process is repeated. Isolated magnets are transferred to a second rotatable base magnet, which establishes their polarity and restrains them against unintended magnetic aggregation.

The empty chassis is secured using the tailored end-effector and lowered onto individual micromagnets to embed them sequentially. Magnets 1 and 3 are inserted with the same polarity orientation, after which the base magnet is rotated by 180\degree\ for insertion of magnets 2 and 4 with the opposite orientation (Fig.~\ref{fig:Compliant}(h), (i)). The distributed contact and positional constraint provided by the end-effector facilitate insertion while limiting chassis deformation, and all four magnets are integrated with alternating polarity (Fig.~\ref{fig:Compliant}(j)). The workflow is compatible with automated sequencing; autonomous execution of the entire process is not evaluated in this study.

\section{Generalized Fabrication and Assembly Design Guidelines}
\label{sec:guidelines}

\begin{table}[!t]
\caption{Manufacturing challenges and transferable design guidelines}
\label{tab:guidelines}
\centering
\footnotesize
\setlength{\tabcolsep}{3pt}
\renewcommand{\arraystretch}{1.14}
\begin{tabularx}{\columnwidth}{@{}>{\raggedright\arraybackslash}p{0.24\columnwidth}>{\raggedright\arraybackslash}X>{\raggedright\arraybackslash}X@{}}
\hline
\textbf{Challenge} & \textbf{Generalized design guideline} & \textbf{Implementation in this work}\\
\hline
Joint immobilization & Select gaps for printability, resin removal, and allowable mechanical play. & Radial/axial clearances; solvent rinsing (rigid chain).\\ \hline
Unsupported overhang & Maintain support paths for vulnerable features throughout printing. & Substrate-connected hinge micro-supports (rigid chain).\\ \hline
Linkage weakness or interference & Separate writing-block boundaries from functional joint and deformation regions. & Segmentation within magnet housings (both chains).\\ \hline
Large soft prints deform or detach & Consider writing-block count, stitching, adhesion, and structural compliance when selecting print scale. & Reduced scale and plasma-treated substrate (compliant chain).\\ \hline
Localized gripping damage & Distribute assembly loads over mechanically suitable contact surfaces. & Conforming, distributed-contact end-effector (compliant chain).\\ \hline
Unintended joint motion & Temporarily constrain functional DOFs during component insertion. & Removable alignment frame (rigid) or end-effector confinement (compliant).\\ \hline
Difficult frame release & Provide preferential separation regions away from functional features. & Thin connectors with selected writing-block boundaries.\\ \hline
Variable insertion force & Accommodate dimensional variations through individual component insertion. & Sequential magnet insertion under normal loading.\\ \hline
Polarity ambiguity & Maintain an orientation reference and separate alignment from insertion when necessary. & Adhesive pad with polarity grouping (manual) or rotatable base magnet (assisted).\\
\hline
\end{tabularx}
\end{table}

The manufacturing strategies in Sections~\ref{sec:rigid} and~\ref{sec:compliant} can be abstracted into a three-stage mobility-management framework: preserving intended inter-module mobility during fabrication, temporarily constraining unwanted relative motion during assembly, and releasing the assembly constraints before verifying functional mobility. This separation of manufacturing and operational constraints provides a common design rationale for articulated and compliant chains. Table~\ref{tab:guidelines} summarizes the identified challenges, corresponding guidelines, and their implementation in this work. The guidelines include experimentally encountered difficulties and engineering considerations. Functional magnetic motion is verified only for the rigid specimen.

For articulated microstructures, clearance selection illustrates the need to satisfy both fabrication and operational requirements. For a given clearance $c$, a conceptual design window can be expressed as
\begin{equation}
\max\{c_{\mathrm{print}},c_{\mathrm{dev}},c_{\mathrm{motion}}\}
\leq c \leq c_{\mathrm{play}},
\label{eq:clearance_window}
\end{equation}
Here, $c_{\mathrm{print}}$ is the minimum separation required by the printing process, $c_{\mathrm{dev}}$ the separation required for developer accessibility and resin evacuation, $c_{\mathrm{motion}}$ the minimum separation required to avoid mechanical interference, and $c_{\mathrm{play}}$ the maximum allowable clearance imposed by joint play and structural stability. The bounds should be evaluated separately for radial and axial clearances under the selected manufacturing conditions. Equation~\eqref{eq:clearance_window} is a qualitative selection criterion rather than an experimentally calibrated model. The upper clearance bound is also relevant to actuation, as excessive mechanical play may introduce lost motion and reduce the predictability of module displacement.

With magnet side length $a=250$~$\mu$m, the radial and axial clearance ratios of the rigid chain are $r/a\approx0.10$ and $t/a=0.10$, respectively, for IP-Q printed with a 10$\times$ objective. These values serve as implementation-specific reference parameters rather than universal clearance prescriptions; other photoresists, objectives, or scales may shift the bounds in~\eqref{eq:clearance_window}.

Similarly, temporary alignment structures should provide sufficient stiffness to withstand insertion and magnetic interaction loads while allowing release without compromising functional joints. Writing-block boundaries may therefore be excluded from functional linkages yet intentionally introduced at removable attachment points. This distinction connects the printing segmentation strategy to the subsequent assembly and release requirements. The resulting guidelines may inform other compliant or articulated microstructures with different module counts and magnet orientation patterns, provided that material-specific and process-specific constraints are evaluated. 

\section{CONCLUSIONS AND FUTURE WORKS}

This work presents fabrication and assembly strategies for rigid-jointed and compliant modular magnetic chains toward snake-like microrobots. At the 250~$\mu$m magnet scale, controlled joint clearances, substrate-connected supports, joint-aware writing-block segmentation, and removable alignment structures facilitate fabrication and manual magnet integration. A three-module rigid specimen exhibits relative module motion under an 18~mT, 1~Hz rotating magnetic field in two experimental planes. A four-module IP-PDMS chain architecture with rhombus-shaped elastomeric linkages and 100~$\mu$m magnets was also explored, fabricated, and assembled using micromanipulator-assisted insertion with tailored end-effectors.

The manufacturing considerations are generalized into a mobility-management framework that preserves intended mobility during fabrication, temporarily constrains it during assembly, and releases assembly constraints before functional verification. The proposed guidelines provide a manufacturing basis for articulated magnetic microstructures.

This work establishes fabrication and assembly feasibility of articulated microjoints for the creation of snake-like microrobots. Microrobot functional performance has not been performed. Manual assembly is not reliable at the 100~$\mu$m scale, and each architecture explored requires one-by-one handling of discrete magnets, which limits throughput and further miniaturization. Approaches that integrate magnetic material during or after printing without discrete magnets are a possible route around point.

Future work will investigate joint dynamics, including friction and inter-module magnetic interactions, and will quantitatively evaluate the actuation of both rigid and compliant architectures. Comparative experiments with alternative magnet orientation patterns and functional demonstrations in confined channels and fluidic environments will be required to establish application-level advantages. Alternative magnetic material integration and systematic characterization of fabrication and assembly parameters are additional directions for improving manufacturing scalability.

\section*{ACKNOWLEDGMENT}
This work was supported by Purdue University Institute for Cancer Research, DDMS Program Special Projects Award 2025-26. The authors acknowledge the facility access at Purdue University's Birck Nanotechnology Center.

\bibliographystyle{unsrt}
\bibliography{reference}

\end{document}